%% file: root.tex
\documentclass[letterpaper, 10 pt, conference]{ieeeconf}

\IEEEoverridecommandlockouts

\usepackage{booktabs}
\usepackage{placeins}
\usepackage{bm}
\usepackage{amsmath}
\usepackage{amssymb}
\usepackage{siunitx}
\usepackage{graphicx}
\usepackage{multirow}
\usepackage{microtype}

\usepackage{tikz}
\usetikzlibrary{positioning, arrows.meta}

\makeatletter
\let\NAT@parse\undefined
\makeatother
\usepackage{hyperref}

\title{\LARGE \bf
Robust Leveling Control for a Mobile Free-Floating Testbed 
}

\author{Jakob Middelberg$^{*, 1,2}$, Blanka Burchard$^{*, 1,2}$, Janne Janzen$^{1,2}$, and Shubham Vyas$^{1}$%
\thanks{This work is partially funded by the project ActGPT (grant number 01IW25002) funded
by the Federal Ministry of Research, Technology and Space (BMFTR), by ESA-ESTEC for the LEV3-Controller project, and is supported with funds from the federal state of Bremen for setting up the Underactuated Robotics Lab (265/004-08-02-02-30365/2024-102966/2024-740847/2024). Further, this work has been partially supported by the German Federal Ministry of Research, Technology and Space (BMFTR) under the Robotics Institute Germany (RIG). Special thanks goes to \mbox{Matic Markovič} for his help and technical guidance on the system.}%
\thanks{$^{*}$Equal Contributors. $^{1}$Robotics Innovation Center, DFKI, Bremen, Germany. {\tt\small firstname.lastname@dfki.de}, $^{2}$University of Bremen, Bremen 28359, Germany}%
}

\begin{document}

\maketitle
\thispagestyle{empty}
\pagestyle{empty}

\begin{abstract}
Free-floating space robotics missions, including active debris removal (ADR) and on-orbit servicing (OOS), require extensive ground-based testing before flight.
Typically, flat-floor facilities are used to simulate a frictionless space-like environment.
While they offer stable conditions, those facilities are expensive to build and maintain.
Therefore, the idea of inverting the flat-floor principle by mounting air bearings on a moving base equipped with a leveling system to compensate for uneven floors is being examined.
In this paper, we regard Rootless-3, a system built by the European Space Agency (ESA) to test the inverted flat-floor principle.
We derive the full forward and inverse kinematics of its leveling mechanism, which is a rotary Stewart platform with three degrees of freedom.
Moreover, we introduce three control strategies for this mechanism and describe their performance.
Particularly, we assess two robust control methods on this leveling task, namely $\mathcal{H}_\infty$ Control and Sliding Mode Control (SMC), and compare them with a classical PID controller. Experimental results show that the $\mathcal{H}_\infty$ and SMC controllers settle an order of magnitude faster than the PID baseline, while all three achieve sub-millidegree leveling precision in steady state.

\end{abstract}

\section{Introduction}
\input{sections/introduction}

\section{Background}
\input{sections/background}

\section{Experimental Results}
\input{sections/experimental_results}

\section{Conclusions}
\input{sections/conclusion}

\section{Declaration of use of AI}
Generative AI was used in preparing this work.
Claude Opus~5 (Anthropic) was used to assist with software development, illustration, and proofreading text.
The authors reviewed and edited all outputs and take full responsibility.

\bibliographystyle{IEEEtran}
\bibliography{IEEEabrv, references}

\end{document}

%% file: sections/introduction.tex
An essential step in the development of guidance,
navigation, and control (GNC) algorithms for space missions such as CubeSat
operations, active debris removal (ADR), in-orbit assembly, and on-orbit servicing (OOS) is thorough ground-based testing.
The need to validate these algorithms under representative conditions that
cannot be reproduced directly on the ground has motivated the development of various testbeds, including numerical simulation, parabolic flight,
neutral-buoyancy facilities, and air-bearing platforms, each trading off
accuracy, cost, and experiment duration \cite{wilde2019}.

Among these, air-bearing flat-floor facilities are the most common way to emulate the maneuvering dynamics of free-floating spacecraft.
A possible experiment scenario is the detumbling of space debris by a robotic ADR mission as described by Vyas et al. \cite{vyas_post-capture_2023}.
Regarding the development of controllers for free-floating systems, several approaches have been covered, including trajectory optimization and tracking for a thruster-actuated floating platform \cite{bredenbeck_trajectory_2022}, quaternion-based LQR control \cite{vyas_quaternion_2022}, and model predictive control for thruster-actuated systems \cite{stark_mixed_2026, taborda_convex_2024}.
The required facilities, however, demand substantial infrastructure and precisely leveled floors, which makes them costly and limits their accessibility, particularly
for smaller research groups and educational institutions.
To overcome these limitations, the \textit{Rootless} concept inverts the flat-floor
principle by mounting the air-bearing surface on a mobile robot rather than
relying on a fixed precision floor. This makes free-floating experiments
possible in any indoor environment, at comparatively low cost, and on a scale
suitable for university and educational use. This, however, requires an active
leveling mechanism that compensates for uneven floors so that the air-bearing
plate remains horizontal during operation.

\begin{figure}[t]
    \centering
    \includegraphics[width=\linewidth]{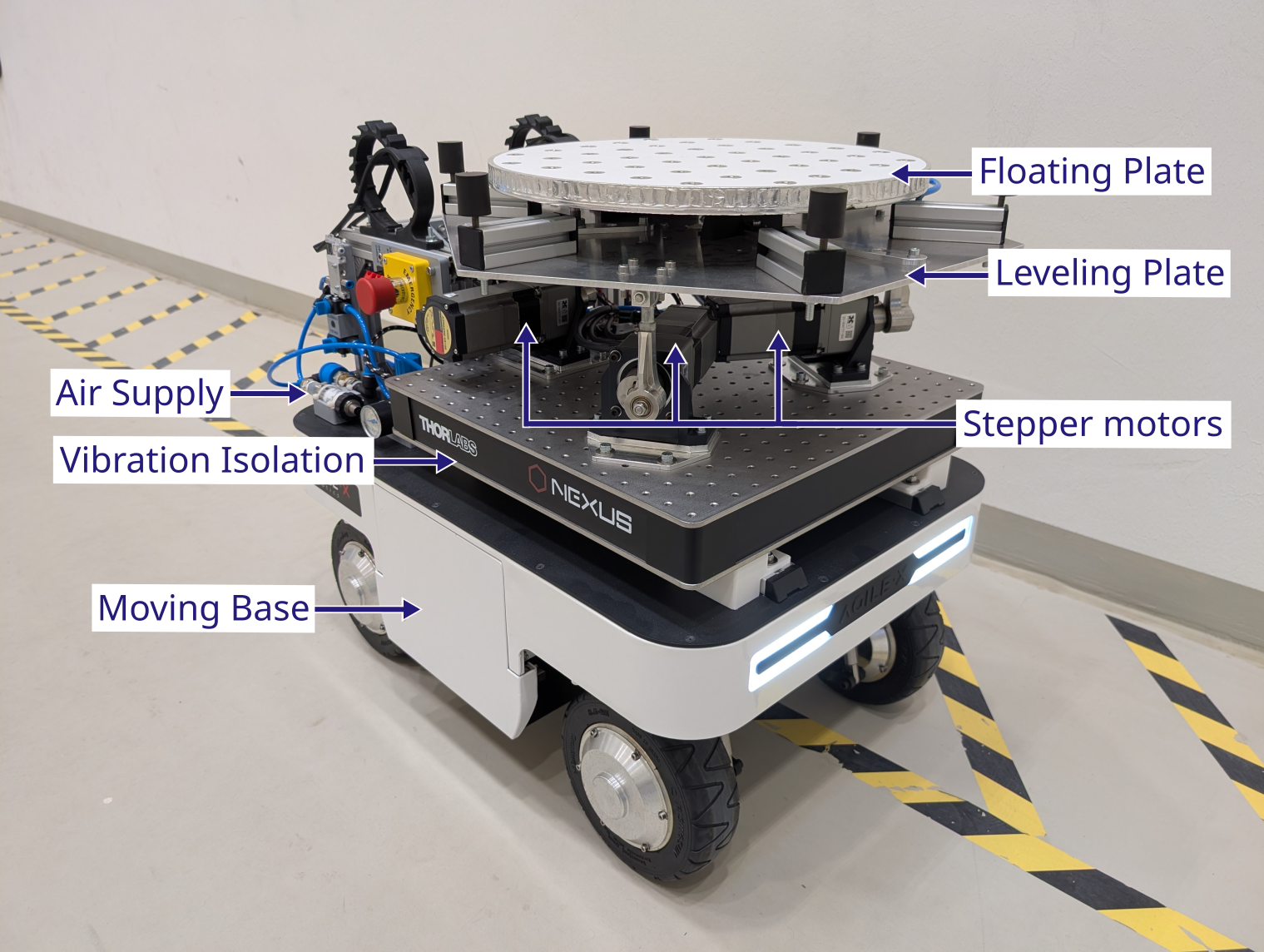}
    \caption{Rootless-3: A mobile free-floating testbed (Annotated Overview). Inverting the flat-floor principle requires an omnidirectional base, air bearings, a floating plate, vibration isolation and an active leveling system.}
    \label{fig:rl3_photo}
    \vspace{-0.5cm}
\end{figure}

This paper presents the kinematic analysis, control design, and performance characterization of the leveling mechanism of Rootless-3, the latest generation of this testbed, shown in Figure \ref{fig:rl3_photo}. 
The main contributions of this work are: 
(i)~The~forward and inverse kinematics of the rotary-actuated \mbox{3-DoF} Stewart leveling platform introduced in \mbox{Rootless-3}; 
(ii)~A leveling pipeline for this platform within which three standard controllers (PID, $\mathcal{H}_\infty$, SMC) are implemented and compared; and 
(iii)~An experimental characterization on hardware, demonstrating sub-millidegree steady-state leveling precision.

%% file: sections/background.tex
Air-bearing platforms create a thin film of pressurized gas between a floating object and a surface, allowing near-frictionless motion that emulates the maneuvering dynamics of free-floating spacecraft. 
They are either spherical or planar, simulating different rotational or translational degrees of freedom.
Rybus et al.~\cite{rybus2024} present key functionalities and design parameters of both classes.
In the planar case, air-bearing tables and flat-floor facilities represent a trade-off between workspace and infrastructure.
Tables are self-contained and do not require a dedicated flat floor, but their workspace is inherently constrained to the table surface. 
However, the smaller area permits the use of flatter, smoother materials such as glass or granite, in contrast to the epoxy used for larger floors \cite{rybus2016}.
Flat-floor facilities instead provide a wide, leveled surface across which multiple free-floating platforms can operate simultaneously. 
Several such facilities exist internationally, including NASA's Air Bearing Floor~\cite{wilde2019}, DLR's TEAMS testbed
\cite{schlotterer2010}, Florida Tech's ORION facility~\cite{wilde2016orion}, and ESA's Orbital
Robotics and GNC Laboratory (ORGL) at ESTEC~\cite{kolvenbach2016}.
Building and maintaining such a floor is costly and labor-intensive. 
The ORGL facility, for instance, required a multi-layer epoxy floor verified by laser tracking to keep its maximum surface deviation below $\qty{1}{mm}$, so that local roughness remains well below the tens-of-microns air gap of the bearings \cite{kolvenbach2016}. 
To address these limitations, ESA's Automation and Robotics section developed the Robotic
Testbed for Floating-Dynamics Simulation (Rootless)~\cite{kolvenbach2016}, which merges
the air-bearing principle with mobile robot technology. Upward-facing air-bearing pucks are mounted on a KUKA YouBot omnidirectional robot, and a lightweight interface plate carrying the payload floats freely above them.  As the plate drifts under external forces, its displacement relative to the robot base is
continuously measured, and the robot repositions itself to remain underneath the plate's center.
This eliminates the need for a precision floor while still allowing for a wider workspace
and longer experiment duration. 
The system described in this paper, Rootless-3, employs an active self-leveling platform. 
The leveling subsystem compensates for floor unevenness to keep the air-bearing surface horizontal. It can also impose a controlled tilt to induce a gravity-like drift in a commanded direction. The mechanism follows the general class of
parallel platforms introduced by Stewart~\cite{stewart1965}, though no directly equivalent
kinematic formulation for a rotary-actuated \mbox{3-Degrees-of-Freedom} (3-DoF) variant of this type has been
found in the existing literature.

\subsection{System Description}\label{sec:system_description}
The floating testbed examined in this paper is called Rootless-3 and was designed and built by ESA.
Figure \ref{fig:rl3_photo} shows the complete system.
As its base platform, \mbox{Rootless-3} uses the AgileX Ranger Mini 2.0 omnidirectional unmanned ground vehicle (UGV).
Attached on top is a vibration isolation plate which carries the leveling system.
Its actuators control the inclination of the leveling plate, which in turn holds the floating plate.
The floating plate slides over the three air-bearings that are mounted on top of the leveling plate, experiencing near-zero friction.
An onboard computer (OBC), a pressure regulation system, and the required electronics are mounted in the back part of the moving base.
The~OBC is a small form factor PC, equipped with an Intel i7-4500U processor and 8 GB RAM, running Ubuntu 24.04.
For future applications, a camera is installed on the leveling plate to track the floating plate's movement.
\begin{figure}[t]
    \vspace{0.2cm}
    \centering
    \includegraphics[width=\linewidth]{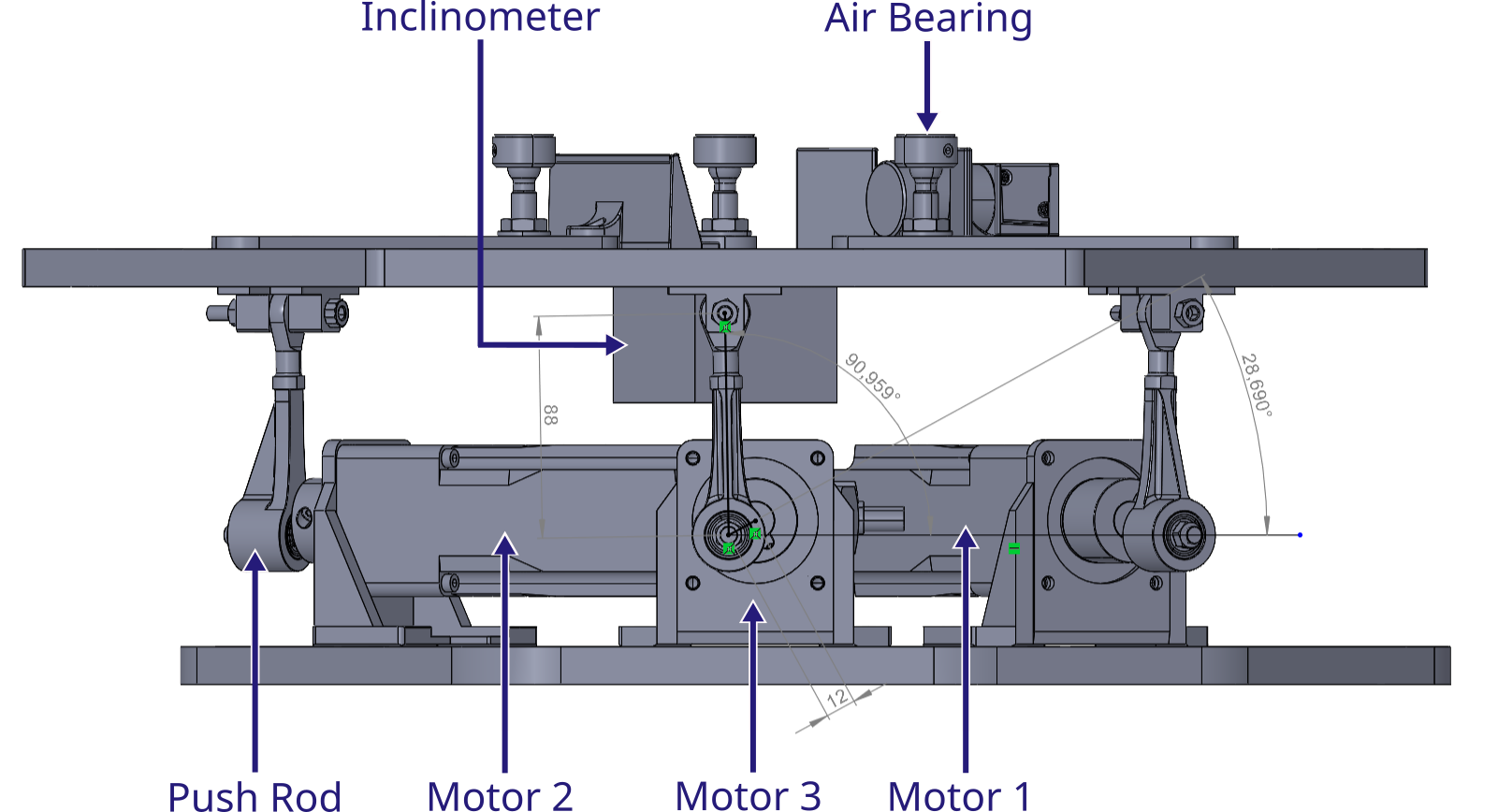}
    \caption{CAD rendering of the leveling system. The rotation axes of motors two and three pass through the origin, while the rotation axis of motor one lies parallel to the x-axis.}
    \label{fig:rootless_cad}
    \vspace{-.7cm}
\end{figure}
Figure \ref{fig:rootless_cad} shows a CAD view of the leveling system.
It is actuated by three AZM66MKH-HS100 stepper motors. 
Each motor is equipped with an integrated 100:1 harmonic gear drive, providing near-zero backlash and high torque density. 
The output resolution is set to 0.0036°/pulse and the maximum speed to 27 rpm.
A mechanical absolute encoder enables closed-loop position feedback, and an integrated electromagnetic brake provides secure holding when unpowered. 
Motors are controlled using the manufacturer's AZD-KD driver, which accepts velocity commands at a maximum update rate of 100 Hz.
All motors rotate in the range of $0^\circ$ to $180^\circ$.
Attached underneath the leveling platform, an inclinometer measures the current pitch and roll angles in world frame.
The instrument is a Sherborne Sensors DSIC Digital Servo Inclinometer which provides an absolute accuracy of 0.05° against the true input angle. 
We operate the instrument at a resolution of $5.73\times10^{-4}$ degrees.
The measurement update rate is set to 5 readings per second.
Internally, a low-pass filter is configured with a -3dB cutoff at 1 Hz, suppressing higher frequency components. 

\subsubsection{Forward Kinematics}
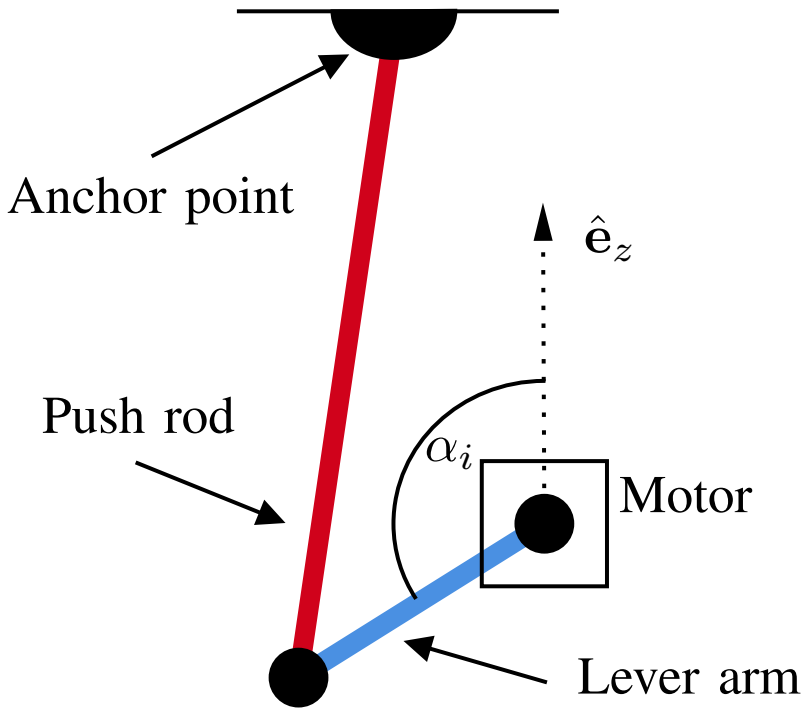
\begin{figure}[t]
    \vspace{0.2cm}
    \centering    
    
    \tikzset{every picture/.style={line width=0.75pt}}
    
    \begin{tikzpicture}[x=0.75pt,y=0.75pt,yscale=-0.8,xscale=0.8]
    
    \draw [color={rgb, 255:red, 74; green, 144; blue, 226 }  ,draw opacity=1 ][line width=3.75]    (212.33,245) -- (289.44,196.73) ;
    \draw [color={rgb, 255:red, 208; green, 2; blue, 27 }  ,draw opacity=1 ][line width=3.75]    (212.33,245) -- (243,36) ;
    \draw   (269.81,177.09) -- (309.08,177.09) -- (309.08,216.36) -- (269.81,216.36) -- cycle ;
    \draw  [dash pattern={on 0.84pt off 2.51pt}]  (289.44,196.73) -- (289.01,98) ;
    \draw [shift={(289,96)}, rotate = 89.75] [fill={rgb, 255:red, 0; green, 0; blue, 0 }  ][line width=0.08]  [draw opacity=0] (12,-3) -- (0,0) -- (12,3) -- cycle    ;
    \draw  [draw opacity=0] (249.19,220.31) .. controls (244.7,213.46) and (242.11,205.38) .. (242.11,196.73) .. controls (242.11,171.99) and (263.3,151.93) .. (289.44,151.93) .. controls (289.56,151.93) and (289.67,151.93) .. (289.78,151.93) -- (289.44,196.73) -- cycle ; \draw   (249.19,220.31) .. controls (244.7,213.46) and (242.11,205.38) .. (242.11,196.73) .. controls (242.11,171.99) and (263.3,151.93) .. (289.44,151.93) .. controls (289.56,151.93) and (289.67,151.93) .. (289.78,151.93) ;  
    \draw    (193,36) -- (243,36) -- (294,36) ;
    \draw  [fill={rgb, 255:red, 0; green, 0; blue, 0 }  ,fill opacity=1 ] (261.5,35.83) .. controls (261.5,35.88) and (261.5,35.94) .. (261.5,36) .. controls (261.5,44.08) and (252.88,50.63) .. (242.25,50.63) .. controls (231.62,50.63) and (223,44.08) .. (223,36) -- (242.25,36) -- cycle ;
    \draw  [fill={rgb, 255:red, 0; green, 0; blue, 0 }  ,fill opacity=1 ] (203.58,245) .. controls (203.58,240.17) and (207.5,236.25) .. (212.33,236.25) .. controls (217.17,236.25) and (221.08,240.17) .. (221.08,245) .. controls (221.08,249.83) and (217.17,253.75) .. (212.33,253.75) .. controls (207.5,253.75) and (203.58,249.83) .. (203.58,245) -- cycle ;
    \draw  [fill={rgb, 255:red, 0; green, 0; blue, 0 }  ,fill opacity=1 ] (280.69,196.73) .. controls (280.69,191.89) and (284.61,187.98) .. (289.44,187.98) .. controls (294.28,187.98) and (298.19,191.89) .. (298.19,196.73) .. controls (298.19,201.56) and (294.28,205.48) .. (289.44,205.48) .. controls (284.61,205.48) and (280.69,201.56) .. (280.69,196.73) -- cycle ;
    \draw    (166.25,81.5) -- (225.58,50.88) ;
    \draw [shift={(228.25,49.5)}, rotate = 152.7] [fill={rgb, 255:red, 0; green, 0; blue, 0 }  ][line width=0.08]  [draw opacity=0] (8.93,-4.29) -- (0,0) -- (8.93,4.29) -- cycle    ;
    \draw    (161.25,177.5) -- (205.47,195.38) ;
    \draw [shift={(208.25,196.5)}, rotate = 202.01] [fill={rgb, 255:red, 0; green, 0; blue, 0 }  ][line width=0.08]  [draw opacity=0] (8.93,-4.29) -- (0,0) -- (8.93,4.29) -- cycle    ;
    \draw    (290.25,246.5) -- (248.13,234.33) ;
    \draw [shift={(245.25,233.5)}, rotate = 16.11] [fill={rgb, 255:red, 0; green, 0; blue, 0 }  ][line width=0.08]  [draw opacity=0] (8.93,-4.29) -- (0,0) -- (8.93,4.29) -- cycle    ;
    
    \draw (250,168) node [anchor=north west][inner sep=0.75pt]   [align=left] {$\displaystyle \alpha _{i}$};
    \draw (311.08,180.09) node [anchor=north west][inner sep=0.75pt]   [align=left] {Motor};
    \draw (130,155) node [anchor=north west][inner sep=0.75pt]   [align=left] {Push rod};
    \draw (298,237) node [anchor=north west][inner sep=0.75pt]   [align=left] {Lever arm};
    \draw (119,86) node [anchor=north west][inner sep=0.75pt]   [align=left] {Anchor point};
    \draw (300,98) node [anchor=north west][inner sep=0.75pt]   [align=left] {$\displaystyle \hat{\mathbf{e}}_{z}$};
    
    \end{tikzpicture}
    
    \caption{Leveling mechanics: Each motor is connected to a lever arm $l$ (blue), which moves a push rod $r$ (red) up- or downwards to raise or lower the leveling platform, which is attached at an anchor point $\mathbf{P}_i$ (distances not to scale).}
    \label{fig:leveling_mechanics_2D}
    \vspace{-0.5cm}
\end{figure}

The mapping of the three motor angles ($\alpha_1, \alpha_2, \alpha_3 \in \mathbb{R}$) to pitch ($\theta$), roll ($\varphi$), and height ($h$) of the platform defines our forward kinematics (FK) problem.
Finding these quantities requires solving for the geometric constraints of the parallel kinematics.
Each motor rotates a lever arm, which is connected via a push rod to an anchor point on the leveling plate.
Figure \ref{fig:leveling_mechanics_2D} shows the geometry of the actuation mechanism.
The three anchor points $\mathbf{P}_{1,2,3}$ form the vertices of an equilateral triangle.
Given the robot parameters $r=88~\si{\mm}$ (push rod length), $l=12~\si{\mm}$ (lever arm length), and \mbox{$L=346.41~\si{\mm}$} (equilateral triangle side length), we solve the FK in several steps.
First, we compute the tip position $\mathbf{l}_i$ of the lever arm, since every motor $i$ rotates a lever arm around a fixed axis.
This is done via the Rodrigues rotation formula:
\begin{equation}
  \mathbf{l}_i = \mathbf{v}_{i}\cos{\alpha_i}
    + (\hat{\mathbf{k}}_i \times \mathbf{v}_{i})\sin{\alpha_i}
    + \hat{\mathbf{k}}_i\,(\hat{\mathbf{k}}_i \cdot \mathbf{v}_{i})(1 - \cos{\alpha_i}).
  \label{eq:rodrigues}
\end{equation}
Here, $\alpha_i$ denotes the motor angle measured from the vertical, $\mathbf{v}_i$  the position vector of the unrotated lever arm tips, and $\hat{\mathbf{k}}_i$ the normalized rotation axis.
Table \ref{tab:lever_arm_plane_params} shows the support and normal vectors of the planes in which the lever arms rotate.
\begin{table}[b]
    \caption{Support and normal vectors of the rotation planes \\ (all values in mm)}
    \begin{tabular}{cll}
    \toprule
    Motor & Normal $\mathbf{n}_i$ & Support $\mathbf{s}_i$ \\
    \midrule
    1 & $(1,0,0)^\top$ & $(0,174.144,0)^\top$ \\
    2 & $(-179.205,-103.464,0)^\top$ & $(-179.205,-103.464,0)^\top$ \\
    3 & $(179.205,-103.464,0)^\top$ & $(179.205,-103.464,0)^\top$ \\
    \bottomrule
    \end{tabular}
    \label{tab:lever_arm_plane_params}
\end{table}
The unrotated lever arm tip positions $\mathbf{v}_i$ are therefore:
\begin{equation}
    \mathbf{v}_i = \mathbf{s}_i + (0,0,l)^\top .
\end{equation}
Since the rotation axis of motor 1 does not go through the origin, we have to add a fixed translation offset \mbox{$\Delta\mathbf{t}_1=(-174.144, 174.144, 0)^\top$ (in mm)} after the rotation:
\begin{align}
    \mathbf{l}_1 &= \mathrm{rodrigues}(\hat{\mathbf{n}}_1, \mathbf{v}_1, -\alpha_1 )\,+\, \Delta\mathbf{t}_1 \\
    \mathbf{l}_2 &= \mathrm{rodrigues}(\hat{\mathbf{n}}_2, \mathbf{v}_2, -\alpha_2 ) \\
    \mathbf{l}_3 &= \mathrm{rodrigues}(\hat{\mathbf{n}}_3, \mathbf{v}_3, +\alpha_3 ).
\end{align}
Note that the angles of motors 1 and 2 are measured in the clockwise direction, while the angle of motor 3 is measured in the counter-clockwise direction.
After obtaining the lever arm tip positions, we need to find the three anchor points $\mathbf{P}_1$, $\mathbf{P}_2$, and $\mathbf{P}_3$, which define the leveling plane.
For this, we define a constraint system, consisting of 9 equations and 9 unknowns.
First, we know that every anchor point $\mathbf{P}_i$ has to lie inside its respective push-rod plane
\begin{equation}
    \mathbf{n}_i \cdot \mathbf{P}_i = \mathbf{n}_i \cdot \mathbf{s}_i = \mathbf{d}_i.
\end{equation}
Second, the distance between the lever arm tip positions $\mathbf{l}_i$ and the anchor points must be equal to $r=88~\si{\mm}$:
\begin{equation}
    \|\mathbf{P}_i - \mathbf{l}_i\|^2 = r^2.
\end{equation}
Third, the distance between the anchor points must equal the equilateral triangle side length of $L=346.41~\si{\mm}$:
\begin{align}
  \|\mathbf{P}_1 - \mathbf{P}_2\|^2 &= L^2 \\
  \|\mathbf{P}_1 - \mathbf{P}_3\|^2 &= L^2 \\
  \|\mathbf{P}_2 - \mathbf{P}_3\|^2 &= L^2.
\end{align}
The constraint system now contains three linear and six quadratic equations.
We obtain the anchor points by solving the system with \texttt{scipy} \cite{2020SciPy-NMeth}, using the initial guess $\mathbf{x}_0$:
\begin{equation}
      \mathbf{x}_0 = \left[\,(\mathbf{l}_1 + r\,\hat{\mathbf{e}}_z)^\top,\;
                     (\mathbf{l}_2 + r\,\hat{\mathbf{e}}_z)^\top,\;
                     (\mathbf{l}_3 + r\,\hat{\mathbf{e}}_z)^\top\,\right]^\top.
\end{equation}
The three anchor points define the leveling plane, which has the normalized plane normal vector $\mathbf{\hat{n}}_p$
\begin{equation}
    \mathbf{n}_p = (\mathbf{P}_1 - \mathbf{P}_2) \times (\mathbf{P}_1 - \mathbf{P}_3), \, \mathbf{\hat{n}}_p = \mathbf{n}_p \cdot \|\mathbf{n}_p \|^{-1}
\end{equation}
From $\mathbf{\hat{n}}_p$ we can extract the pitch ($\theta$) and roll ($\varphi$) angles
\begin{align}
    \theta &= \mathrm{atan2}(\hat{n}_{p,x}, \hat{n}_{p,z}) \\
    \varphi   &= \arcsin(-\hat{n}_{p,y}).
\end{align}
Finally, the platform height ($h$) is the z-intercept of the platform plane, concluding the FK algorithm:
\begin{equation}
    h = \frac{\mathbf{\hat{n}}_p \cdot \mathbf{P}_1}{\hat{n}_{p,z}}.
\end{equation}

\subsubsection{Inverse Kinematics}
\begin{figure}[h!]
    \centering
    \includegraphics[width=.8\linewidth]{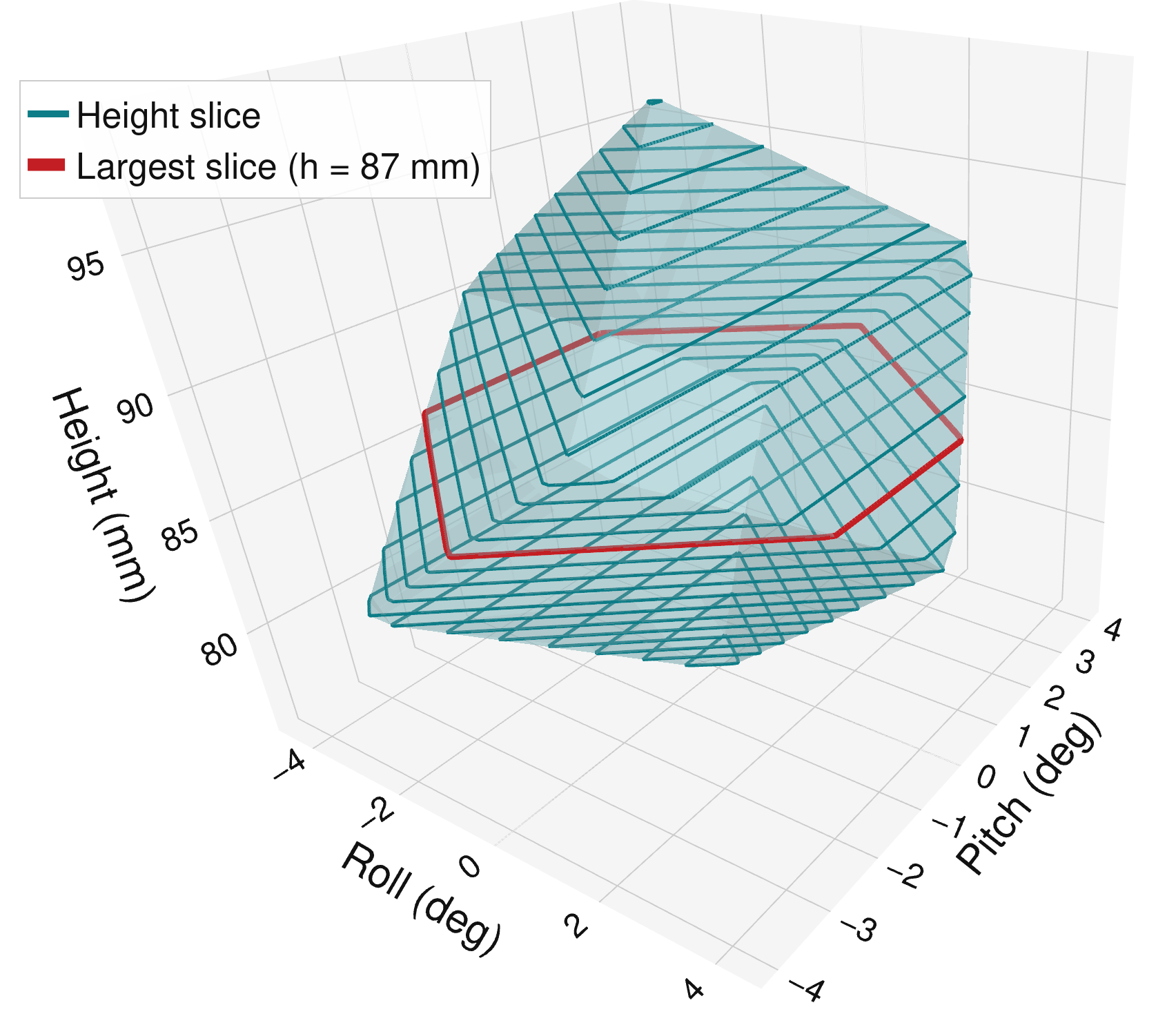}
    \caption{Workspace of Rootless-3, sampled from the IK. The shape resembles a cube, which is standing on one corner. The largest possible range for pitch and roll is highlighted in red.}
    \label{fig:workspace_analysis}
    \vspace{-0.3cm}
\end{figure}

The inverse kinematics (IK) function maps the platform's orientation (pitch, roll) and height to the three motor angles $\alpha_1,\alpha_2,\alpha_3$.
Together with the FK, this completes the kinematic description of the parallel mechanism.
Given the three platform parameters $\theta, \varphi, h$, we first construct a plane normal vector, rotate it by the given angles and add the height translation offset
\begin{align}
    \mathbf{n}_p &= \mathbf{R}_y(\theta)\mathbf{R}_x(\varphi)\mathbf{\hat{e}}_z \\
    \mathbf{n}_p\cdot \mathbf{x} &= \mathbf{n}_p\cdot (0,0,h)^\top = \mathbf{d}_p .
    \label{eq:construct_platform_normal_vector}
\end{align}
This defines the leveling plane in free space.
Further, we define three additional planes, in which the respective motor lever arms rotate.
The parameters of these planes are described in Table \ref{tab:lever_arm_plane_params}.
We can thereby set up the following lever arm plane equations for all three motors:
\begin{equation}
    \mathbf{n}_i\cdot \mathbf{x} = \mathbf{n}_i \cdot \mathbf{s}_i = \mathbf{d}_i .
\end{equation}
The platform anchor points $\mathbf{P}_i$ must lie on the leveling plane and the lever arm plane.
Therefore, we calculate the intersection lines between those planes.
The direction of the intersection line is perpendicular to both plane normals:
\begin{equation}
  \mathbf{u}_i = \frac{\mathbf{n}_p \times \mathbf{n}_i}{\|\mathbf{n}_p \times \mathbf{n}_i\|}.
\end{equation}
We choose the point $\mathbf{p}_{0,i}$ on the intersection line that is closest to the origin as the line's support vector and find it by solving the $3 \times 3$ linear system
\begin{equation}
    \underbrace{\begin{pmatrix} \mathbf{n}_p^\top \\ \mathbf{n}_i^\top \\ \mathbf{u}_i^\top \end{pmatrix}}_{\mathbf{A}_i}
    \mathbf{p}_{0,i}
    =
    \begin{pmatrix} \mathbf{d}_p \\ \mathbf{d}_i \\ 0 \end{pmatrix}.
\end{equation}
Now we can write every point on line $i$ as follows:
\begin{equation}
  \mathbf{P}_i(t_i) = \mathbf{p}_{0,i} + t_i\,\mathbf{u}_i, \qquad t_i \in \mathbb{R}.
\end{equation}
The three anchor points $\mathbf{P}_1, \mathbf{P}_2, \mathbf{P}_3$ must form an equilateral triangle
with side length $L = 346.41\ \text{mm}$:
\begin{equation}
  \|\mathbf{P}_1 - \mathbf{P}_3\| = L, \
  \|\mathbf{P}_3 - \mathbf{P}_2\| = L, \
  \|\mathbf{P}_2 - \mathbf{P}_1\| = L.
\end{equation}
We can therefore define the following residual vector $\mathbf{f}(\mathbf{t})$ using $\mathbf{t} = (t_1, t_2, t_3)^\top$.
We seek $\mathbf{t}^*$ such that $\mathbf{f}(\mathbf{t}^*) = \mathbf{0}$
\begin{equation}
  \mathbf{f}(\mathbf{t}) =
  \begin{pmatrix}
    \|\mathbf{P}_1(t_1) - \mathbf{P}_3(t_3)\| - L \\
    \|\mathbf{P}_3(t_3) - \mathbf{P}_2(t_2)\| - L \\
    \|\mathbf{P}_2(t_2) - \mathbf{P}_1(t_1)\| - L
  \end{pmatrix}.
\end{equation}
The Jacobian $\mathbf{J} = \partial\mathbf{f}/\partial\mathbf{t} \in
\mathbb{R}^{3\times 3}$ is derived using the chain rule.
For a distance $\|\mathbf{P}_a - \mathbf{P}_b\|$, the partial derivative with respect to a parameter $t_i$ that moves $\mathbf{P}_i$ along $\mathbf{u}_i$ is
\begin{equation}
  \frac{\partial\|\mathbf{P}_a - \mathbf{P}_b\|}{\partial t_i}
  = \hat{\mathbf{e}}_{ab} \cdot \frac{\partial (\mathbf{P}_a - \mathbf{P}_b)}{\partial t_i},
  \hat{\mathbf{e}}_{ab} = \frac{\mathbf{P}_a - \mathbf{P}_b}{\|\mathbf{P}_a - \mathbf{P}_b\|}
\end{equation}
Applying this to each component of $\mathbf{f}(\mathbf{t})$ gives the Jacobian:
\begin{equation}
  \mathbf{J} =
  \begin{pmatrix}
     \hat{\mathbf{e}}_{13}\cdot\mathbf{u}_1  & 0  & -\hat{\mathbf{e}}_{13}\cdot\mathbf{u}_3 \\
     0 &  -\hat{\mathbf{e}}_{32}\cdot\mathbf{u}_2  &  \hat{\mathbf{e}}_{32}\cdot\mathbf{u}_3 \\
    -\hat{\mathbf{e}}_{21}\cdot\mathbf{u}_1  &  \hat{\mathbf{e}}_{21}\cdot\mathbf{u}_2 & 0 
  \end{pmatrix}.
\end{equation}
To solve this optimization problem, we use the Levenberg-Marquardt algorithm with Tikhonov damping ($\lambda=10^{-2}$):
\begin{equation}
  (\mathbf{J}^\top\mathbf{J} + \lambda\,\mathbf{I})\,\Delta\mathbf{t}
  = -\mathbf{J}^\top\mathbf{f}(\mathbf{t}),
  \quad
  \mathbf{t} \leftarrow \mathbf{t} + \Delta\mathbf{t} .
\end{equation}
Starting from $\mathbf{t}^{(0)}=\mathbf{0}$, the residual reaches machine precision after around 10 iterations.
Once the anchor points $\mathbf{P}_i$ are known, the \textit{leg length} $k_i$ is the Euclidean distance from the support point $\mathbf{s}_i$ to the anchor:
\begin{equation}
    k_i = \|\mathbf{P}_i - \mathbf{s}_i\| .
\end{equation}
The angle $\beta_i$ is the inclination of the leg vector $(\mathbf{P}_i - \mathbf{s}_i)$
relative to the vertical $z$-axis:
\begin{equation}
  \beta_i = \arccos\!\left(\frac{\mathbf{\hat{e}}_z \cdot (\mathbf{P}_i - \mathbf{s}_i)}{k_i}\right).
\end{equation}
The push rod, lever arm, and leg vector form a triangle.
Applying the law of cosines to this triangle with sides $k_i$, $l$, $r$ gives the angle $\zeta_i$ at the motor shaft, where the lever arm meets the leg vector:
\begin{equation}
  \zeta_i = \arccos\!\left(\frac{k_i^2 + l^2 - r^2}{2\,k_i\,l}\right).
\end{equation}
The total motor angle $\alpha_i$, measured from the vertical, is therefore the sum of $\beta_i$ and $\zeta_i$, concluding the IK algorithm:
\begin{equation}
    \alpha_i = \beta_i + \zeta_i.
\end{equation}
The IK function introduced above $\mathcal{IK}: \mathbb{R}^3 \to \mathbb{R}^3$ maps:
\begin{equation}
  (\theta, \varphi, h) \;\longmapsto\; (\alpha_1, \alpha_2, \alpha_3).
\end{equation}
In order to set up a dynamic model for our controllers, we need to compute its Jacobian $\mathbf{J}_{\mathcal{IK}}$:
\begin{equation}
  \mathbf{J}_\mathcal{IK} =
  \frac{\partial(\alpha_1, \alpha_2, \alpha_3)}{\partial(\theta, \varphi, h)}
  \in \mathbb{R}^{3\times 3}.
\end{equation}
We use JAX' automatic differentiation for this task \cite{jax2018github}.
Figure~\ref{fig:workspace_analysis} shows the workspace of the leveling system.
Based on IK-sampling, we created this 3D representation, which highlights the mechanical limitations of the platform.
The~largest workspace is found at a height of $h=\qty{87}{\mm}$, which is why we keep the desired height fixed at this level in the control loop.
Over 600 workspace samples on an AMD Ryzen AI 5 340, the FK/IK computation and Jacobian evaluation took 0.3 ms on average and 1.4 ms in the worst case. Onboard, the control loop runs smoothly at 100\,Hz.

\subsection{Controllers}\label{sec:controllers}
In order to control the leveling mechanism described in Section~\ref{sec:system_description}, we developed three controllers, namely a PID controller, an $\mathcal{H}_\infty$ controller, and a Sliding Mode Controller (SMC).
Our state space model follows the classical formulation:
\begin{equation}
    \dot{\mathbf{x}} = \mathbf{Ax}+\mathbf{Bu}
\end{equation}
In our case, $\mathbf{x}$ represents the pitch and roll $(\theta, \varphi)^\top$ of the platform, while $\mathbf{u}$ stands for the motor velocities $(\dot{\alpha}_1,\dot{\alpha}_2,\dot{\alpha}_3)^\top$.
Since the platform is stiff, we can set $\mathbf{A}=\mathbf{0}$.
The input matrix $\mathbf{B}$ is the Moore-Penrose inverse of the Jacobian ($\mathbf{J}^{\dagger}_\mathcal{IK}(\mathbf{x})^{2\times 3}$).
Since we do not control the height of the platform, the Jacobian becomes non-square ($3\times 2$), hence requiring the computation of the pseudoinverse.
Our state space model therefore becomes:
\begin{equation}
    \dot{\mathbf{x}} = \mathbf{J}^{\dagger}_\mathcal{IK}(\mathbf{x})\mathbf{u}
\end{equation}

\subsubsection{PID Control}
To have a baseline to test our robust controllers against, we implemented a PID controller, which follows the control law:
\begin{align}
     \mathbf{u} &= \mathbf{J}_\mathcal{IK}(\mathbf{x}) \left( K_p  \mathbf{e}(t) + K_i  \int_0^t \mathbf{e}(\tau)d\tau + K_d  \frac{d\mathbf{e}(t)}{dt} \right)
\end{align}
Here, $\mathbf{e}(t)=\mathbf{x}_d - \mathbf{x}(t)$ is the control error, which we use to calculate the control input $\mathbf{u}$ together with the Jacobian.
Therefore, the weights $K_p, K_i,$ and $K_d$ have the unit $\si{\per\second}$.
For all experiments, we used the following hand-tuned weights, which provide a good tradeoff between overshoot and settling time.
\begin{equation}
    K_p=10,\, K_i=8,\, K_d=0.2
\end{equation}

\begin{figure*}[h!]
    \vspace{0.2cm}
    \centering
    \begin{tikzpicture}[
        auto,
        >=Latex,
        thick,
        block/.style={
            draw, rectangle,
            minimum width=2.2cm, minimum height=0.85cm,
            align=center, font=\small
        },
        sum/.style={
            draw, circle,
            minimum size=0.6cm, inner sep=0pt
        },
        innerblock/.style={
            draw, rectangle, fill=white,
            minimum width=1.8cm, minimum height=0.55cm,
            align=center, font=\small
        },
        freqlabel/.style args={#1}{
            append after command={
                (\tikzlastnode.north east)
                node[font=\scriptsize, draw, inner sep=1.5pt,
                     fill=white, anchor=south west, outer sep=0pt] {#1}
            }
        }
    ]

    \node[sum]                                                     (sum)     {};

    \node[draw, rectangle, minimum width=4.2cm, minimum height=3.6cm,
          freqlabel={100\,Hz}, right=1.8cm of sum] (ctrl) {};
    \node[font=\small, anchor=south] at ([yshift=2pt]ctrl.north) {Controller};
    \node[innerblock] (sub2) at ([xshift=0.5cm]ctrl.center) {H$_\infty$};
    \node[innerblock, above=0.5cm of sub2] (sub1) {PID};
    \node[innerblock, below=0.5cm of sub2] (sub3) {SMC};
    \coordinate (pivot)   at ([xshift=0.5cm]ctrl.west);
    \coordinate (outjoin) at ([xshift=0.3cm]sub2.east);

    \node[block, freqlabel={100\,Hz}, right=1.8cm of ctrl]  (plant)   {Motors};
    \node[block, freqlabel={100\,Hz}, below=1.0cm of ctrl]  (sensor)  {FK};

    \fill (pivot) circle (2pt);
    \draw (ctrl.west)  -- (pivot);
    \draw (pivot) -- (sub1.west);
    \draw[fill=black] (sub1.west) circle (1.5pt);
    \draw[fill=black] (sub2.west) circle (1.5pt);
    \draw[fill=black] (sub3.west) circle (1.5pt);
    \draw (sub1.east) -| (outjoin);
    \draw (sub2.east) -- (outjoin);
    \draw (sub3.east) -| (outjoin);
    \draw (outjoin)   -- (ctrl.east);

    \node[sum,   left=2.0cm of sum]                          (sum2)    {};
    \node[block, freqlabel={1\,Hz},   below=2.5cm of sum2]  (outer)   {Inclinometer};
    \node[block, freqlabel={1\,Hz}, above=1.0cm of ctrl]  (sensor2) {FK};

    \coordinate (ytap) at ([xshift=1.8cm]plant.east);

    \draw[->] (sum.east)   -- node[above] {$\mathbf{e}^{2\times1}$}                (ctrl.west);
    \draw[->] (ctrl.east)  -- node[above] {$\dot{\boldsymbol{\alpha}}^{3\times1}$} (plant.west);
    \draw[->] (plant.east) -- node[pos=0.4, xshift=0.2cm, above] {$\boldsymbol{\alpha}^{3\times1}$}          ++(2.5,0);

    \draw[->] (sum2.east) -- node[above] {$\theta_d,\,\varphi_d$} (sum.west);

    \draw[->] (outer.north) -- node[right, font=\small] {$\theta_{inc},\,\varphi_{inc}$} (sum2.south);

    \coordinate (refin) at ([xshift=-2.0cm]sum2.west);
    \draw[->] (refin) -- node[above] {$\theta_{0},\,\varphi_{0}$} (sum2.west);
    \draw (sum2) +(-0.25, 0.08) node[font=\footnotesize] {};

    \fill (ytap) circle (1.5pt);

    \draw[->] (ytap)        |- (sensor.east);
    \draw[->] (sensor.west) -|
              node[pos=0.25, below, font=\small] {$\theta,\,\varphi$} (sum.south);

    \draw[->] (ytap)         |- (sensor2.east);
    \draw[->] (sensor2.west) -|
              node[pos=0.25, above, font=\small] {$\theta,\,\varphi$} (sum2.north);

    \draw (sum)  +(0.00,  0.00) node[font=\footnotesize] {$+$};
    \draw (sum)  +(0.25, -0.45) node[font=\footnotesize] {$-$};

    \draw (sum2) +(0.00,  0.00) node[font=\footnotesize] {$+$};
    \draw (sum2) +(0.30, 0.45) node[font=\footnotesize] {$-$};

    \end{tikzpicture}
    \caption{Main control loop. The control error $\mathbf{e}^{2\times 1}$ is compensated by one of three available controllers. The inner loop runs at 100 Hz, the slope compensation runs at 1 Hz. The motor angles $\alpha^{3\times 1}$ are read by the motor encoders, $\dot{\alpha}^{3\times1}$ are the commanded motor velocities. A target $\theta_0,\, \varphi_0$ can be given by the user; the ground-slope-corrected target $\theta_d,\, \varphi_d$ is given to the controller.}
    \label{fig:control_loop}
    \vspace{-0.5cm}
\end{figure*}
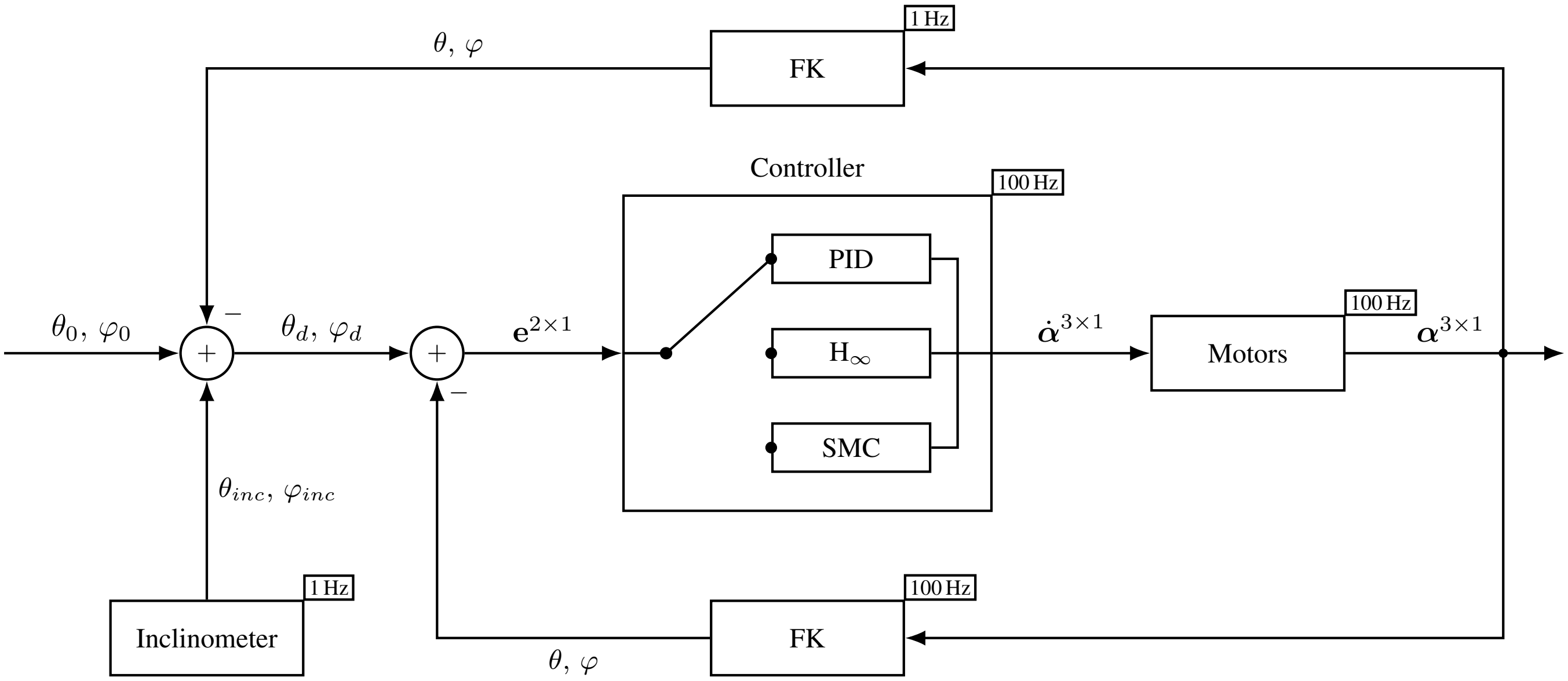

Additionally, we implemented a system for compensating the ground slope automatically.
It uses inclinometer measurements to update the target for the respective controller based on the following approach:
\begin{equation}
    (\theta_d,\, \varphi_d)= (\theta_0,\,\varphi_0) + (\theta_{inc},\, \varphi_{inc}) - (\theta_{FK},\, \varphi_{FK})
\end{equation}
Since the inclinometer measures the current global slope and the FK gives us the current inclination of the leveling plate, we can calculate the ground slope from the difference of the two. 
This difference is then added to the current user target $(\theta_0,\,\varphi_0)$.
Figure \ref{fig:control_loop} shows the complete control loop with the slope compensation system.
The latter is operated at a frequency of 1 Hz, because of the slow update rate of the inclinometer.
For the inner control loop, we choose an operating frequency of 100 Hz, as indicated by the labels. 

\subsubsection{$\mathcal{H}_\infty$ Control}
At its core, $\mathcal{H}_\infty$ is an optimization-based method for 
controller synthesis. The goal is to design a controller that performs 
well even under the worst-case disturbances, formally expressed as 
minimizing the worst-case gain i.e. the 
$\mathcal{H}_\infty$ norm of the closed-loop transfer function 
$T_{zw}$ from disturbance input $w$ to performance output $z$. In practice, a 
sub-optimal formulation is usually pursued. Rather than directly 
minimizing $\|T_{zw}\|_\infty$, one finds all stabilizing controllers 
$K(s)$ satisfying a prescribed \mbox{bound $\gamma > 0$:}
\begin{equation}
    \|T_{zw}\|_\infty = \sup_{\omega \in \mathbb{R}} 
    \bar{\sigma}\left(T_{zw}(j\omega)\right) < \gamma
\end{equation}
where $\bar{\sigma}(\cdot)$ denotes the maximum singular value, and the 
optimal $\gamma^*$ is recovered by bisection \cite{glover1988}.

The method originates with Zames \cite{zames1981}, motivated by 
a limitation of Linear Quadratic Gaussian (LQG) control shown by Doyle 
\cite{doyle1978}: although LQG is $\mathcal{H}_2$-optimal under Gaussian 
noise, it guarantees no stability margins. Replacing the $\mathcal{H}_2$ 
norm with the $\mathcal{H}_\infty$ norm optimizes against the worst-case 
disturbance rather than its average, removing the need to assume a 
disturbance spectrum. Though often perceived as synonymous with robust 
control, robustness is not inherent to $\mathcal{H}_\infty$ synthesis. As 
Kwakernaak \cite{kwakernaak1993} notes, it enters only when uncertainty 
is explicitly modeled in the generalized plant. Doyle \cite{doyle1996} 
argued the two approaches have effectively converged, in the sense that 
robust control adopts $\mathcal{H}_\infty$ optimization as its framework. 
Here the $\mathcal{H}_\infty$ controller is used in its optimal-control 
formulation, without an explicit uncertainty model, on the state-space 
generalized plant \mbox{\cite{glover1988, doyle1989}:}
\begin{equation}
\begin{aligned}
    \dot{\mathbf{x}}(t) &= \mathbf{A}\,\mathbf{x}(t) + \mathbf{B}_1\,\mathbf{w}(t) + \mathbf{B}_2\,\mathbf{u}(t), \\
    \mathbf{z}(t) &= \mathbf{C}_1\,\mathbf{x}(t) + \mathbf{D}_{11}\,\mathbf{w}(t) + \mathbf{D}_{12}\,\mathbf{u}(t), \\
    \mathbf{y}(t) &= \mathbf{C}_2\,\mathbf{x}(t) + \mathbf{D}_{21}\,\mathbf{w}(t) + \mathbf{D}_{22}\,\mathbf{u}(t),
\end{aligned}
\end{equation}
where $\mathbf{u}(t)$ is the control input, $\mathbf{z}(t)$ the performance output, and $\mathbf{y}(t)$ the measured output.
The standard regularity assumptions on 
stabilizability, detectability, and the absence of cross-terms and direct feedthrough are assumed to hold \cite{glover1988, doyle1989}.
The bound $\|T_{zw}\|_\infty < \gamma$ admits an equivalent time-domain 
interpretation, bounding the energy gain from disturbance to performance 
output:
\begin{equation}
    \int_{0}^{\infty} \mathbf{z}^{\top}(t)\,\mathbf{z}(t)\,dt < \gamma^2
    \int_{0}^{\infty} \mathbf{w}^{\top}(t)\,\mathbf{w}(t)\,dt.
\end{equation}
Solving for the controller that achieves this bound yields two algebraic 
Riccati equations, providing the state-feedback and observer gains 
\cite{doyle1989}. Since all states are measurable, only the 
state-feedback gain is required.
The design freedom lies in the choice of $\mathbf{C}_1$ and $\mathbf{D}_{12}$, which weigh the performance output $\mathbf{z}$ and thereby shape the trade-off between tracking performance and control effort. 
In this case, the tracking error on pitch and roll was weighed with dimensionless gains $w_{\mathrm{pitch}} = w_{\mathrm{roll}} = 1.0$, while the motor effort was penalized with $w_{\mathrm{motor}} = 0.005$, yielding a converged value of $\gamma^* = 1.005245$.

\subsubsection{Sliding Mode Control}
The concept of Sliding Mode Control (SMC) emerged from the idea of Variable Structure Control Systems (VSCS) \cite{utkin_variable_1977}.
Rather than having one continuous control law, VSCS employ a switching behavior, combining useful properties of multiple control systems.
In SMC, a switching function is implemented to bring the system towards a \textit{sliding surface} and keep it there \cite{decarlo_variable_1988}.
Once this surface is reached, the controlled system exhibits a complete rejection of so-called \textit{matched uncertainties}.
Those uncertainties act in the same channel as the control input and can represent model mismatches, parameter variations, or external disturbances \cite{edwards_sliding_1998}.
Therefore, SMC is considered to be a \textit{robust control} method.
For our leveling platform, SMC is particularly interesting, because it allows us to compensate kinematic model errors once sliding is established.
In general, SMC can be applied to nonlinear systems of the following form:
\begin{equation}
    \dot{\mathbf{x}} = \mathbf{f}(\mathbf{x}) + \mathbf{g}(\mathbf{x})\mathbf{u}     
\end{equation}
We additionally define the sliding surface $\mathbf{s}$, based on the parameters in $\mathbf{c}^\top$:
\begin{equation}
    \mathbf{s}=\mathbf{c}^\top\mathbf{x}
\end{equation}
In order to reach $\mathbf{s}=0$, we have to satisfy the reachability condition $\mathbf{s}\cdot \dot{\mathbf{s}}<0$. 
We write $\dot{\mathbf{s}} = \mathbf{h}(\mathbf{s})$ and make sure that $\dot{\mathbf{s}}$ has the opposite sign of $\mathbf{s}$.
This is the \textit{reaching law}, which employs the switching function $\Theta(\mathbf{s})$.
\begin{align}
    \mathbf{\dot{s}}=\mathbf{h}(\mathbf{s}(\mathbf{x})) = -\eta\cdot \Theta(\mathbf{s}) - K\mathbf{s} \\
    \Theta(\mathbf{s}) = 
    \begin{cases}
        \text{sgn}(\mathbf{s}) & \text{if } |\mathbf{s}| > \Phi \\
        \frac{\mathbf{s}}{\Phi} & \text{if } |\mathbf{s}| \leq \Phi 
    \end{cases}
\end{align}
Here, the gain parameters $\eta$ and $K$ are introduced, which determine how aggressively the controller tries to reach the sliding surface in a linear ($\eta$) or exponential ($K$) manner, respectively.
The parameter $\Phi$ describes a boundary layer around $\mathbf{s}$ to eliminate the effect of chattering that would otherwise be caused by the discontinuity of the sign function.
Finally, we arrive at the SMC control law:
\begin{equation}
    \mathbf{u}=(\mathbf{c}^\top \mathbf{g}(\mathbf{x}))^{-1}(-\mathbf{c}^\top \mathbf{f}(\mathbf{x}) + \mathbf{h}(\mathbf{s}(\mathbf{x})))
\end{equation}
Since there are no drift dynamics, we can set $\mathbf{f}(\mathbf{x})=0$ and $\mathbf{g}(\mathbf{x}) = \mathbf{J}^{\dagger}_{\mathcal{IK}}(\mathbf{x})$ to arrive at the following system description $\dot{\mathbf{x}}$ and control law $\mathbf{u}$:
\begin{align}
    \dot{\mathbf{x}} &= \mathbf{J}^{\dagger}_{\mathcal{IK}}(\mathbf{x})\mathbf{u} \\
    \mathbf{u} &= (\mathbf{c}^\top \mathbf{J}^{\dagger}_{\mathcal{IK}}(\mathbf{x}))^{\dagger} (\mathbf{h}(\mathbf{s}(\mathbf{x}))) \label{eq:smc_control_law_rl3}
\end{align}
We choose $\mathbf{c}=\mathbf{I}_{2\times2}$ in order to decouple the control of pitch and roll.
Note that \eqref{eq:smc_control_law_rl3} could be simplified in this case.
The remaining SMC parameters are listed below:
\begin{equation}
    \eta=10,\, K=0.01,\, \Phi=0.9 
\end{equation}

%% file: sections/experimental_results.tex
We evaluate the controllers described in Section \ref{sec:controllers} in simulation and on the real hardware without the floating plate and payload mounted.
The same controller parameters were used for all experiments, and
all three controllers were evaluated from the same initial state with internal
controller states zeroed at the start of each
run.
All controller gains listed above were found through manual tuning. An equal amount of time has been spent on each controller to find a gain set that works well for this system.
To examine the transient response of our controllers, we chose a starting position of \mbox{$(\theta=1.0^\circ,\, \varphi=-1.0^\circ)$} and a target state of \mbox{$\theta=\varphi =0^\circ$.}
Additionally, we observe the respective steady-state behavior, after the target has been reached.
For testing the dynamic slope compensation, we command a target of \mbox{$\theta=\varphi =0^\circ$} and observe the system behavior for a period of 60 seconds.
During all real-system trials, the robot is standing still.
All software is written in Python and wrapped in ROS~2 nodes.
For telemetry and telecommand (TM/TC) we use Foxglove.

\subsection{Simulation}
\begin{figure}[h!]
    \centering
    \includegraphics[width=\linewidth]{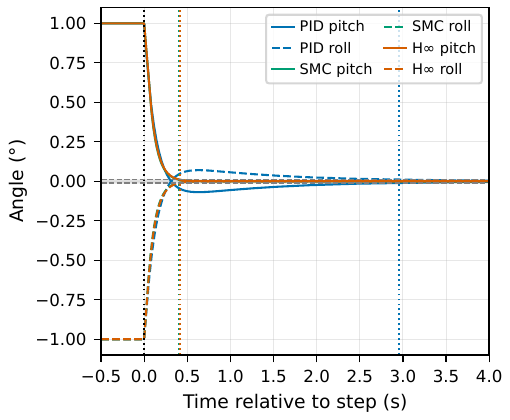}
    \caption{Transient response in simulation: Initial state is $\theta=1.0^\circ,\,\varphi=-1.0^\circ$, target state is $\theta=\varphi=0^\circ$. Vertical dotted lines represent the controllers' settling time (system reaches $\pm\,0.01^\circ$ around the target state). }
    \label{fig:sim_transient}
    \vspace{-0.3cm}
\end{figure}

To test the controller behavior, we implemented a simulation, which replicates the inner control loop shown in Figure \ref{fig:control_loop}.
The motors are replaced by an integrator, and the simulation is run at $1~\si{\kilo\hertz}$.
Motor velocities are capped at 27 rpm, as in the motor driver.
Figure \ref{fig:sim_transient} shows the results obtained from the simulation.
The vertical dotted lines mark the points where the respective controllers reach a region of $\pm0.01^\circ$ around the target state.
These points define the settling time for our controllers.
Both the SMC and $\mathcal{H}_\infty$ controllers show a similar behavior, while the PID takes considerably longer to settle and shows a larger overshoot.
All settling times of the controllers in simulation and on the real system are listed in Table \ref{tab:settling_times}.
Since pitch and roll control are decoupled, no difference in the transient response is observed there.
\subsection{Hardware Tests}
\begin{figure}[h!]
    \centering
    \includegraphics[width=\linewidth]{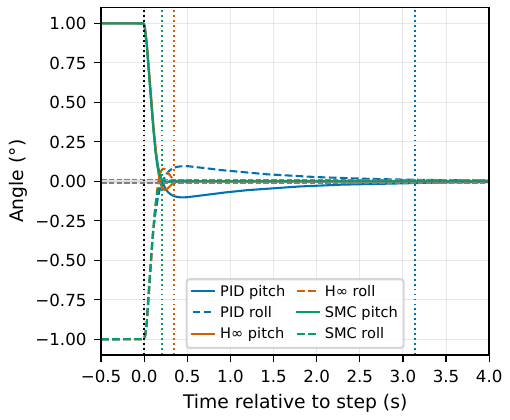}
    \caption{Transient response on the real system: Initial state is $\theta=1.0^\circ,\,\varphi=-1.0^\circ$, target state is $\theta=\varphi=0^\circ$. Vertical dotted lines represent the controllers' settling time (system reaches $\pm\,0.01^\circ$ around the target state).}
    \label{fig:real_controller_comp_transient}
    \vspace{-0.5cm}
\end{figure}

For the experiments on the real hardware, we deployed the controllers on the OBC, which also handled the data recordings.
These include the motor angles over the course of the respective experiment.
For the plots, we converted the recorded motor angles to pitch and roll inclination using our FK algorithm.
Figure \ref{fig:real_controller_comp_transient} shows the transient response of the controllers with their settling times highlighted.
\FloatBarrier
\begin{table}[h!]
    \vspace{0.4cm}
    \centering
    \caption{Simulation vs real system: Time to reach target state in s}
    \begin{tabular}{ccc}
        \toprule
         Controller & Simulation & Real System \\
         \midrule
         PID & 2.958 & 3.140 \\
         $\mathcal{H}_\infty$  & 0.413 & 0.340\\
         SMC & 0.405 & 0.210 \\
         \bottomrule
    \end{tabular}
    \label{tab:settling_times}
\end{table}
\FloatBarrier
The transient response closely matches the simulation results.
Although the two are close, the SMC shows a slightly faster settling time than the $\mathcal{H}_\infty$ controller.
Additionally, a small overshoot of the $\mathcal{H}_\infty$ controller can be observed.
The PID controller behavior does not differ much from the simulation (see Table \ref{tab:settling_times}).
\begin{figure}[h!]
    \centering
    \includegraphics[width=\linewidth]{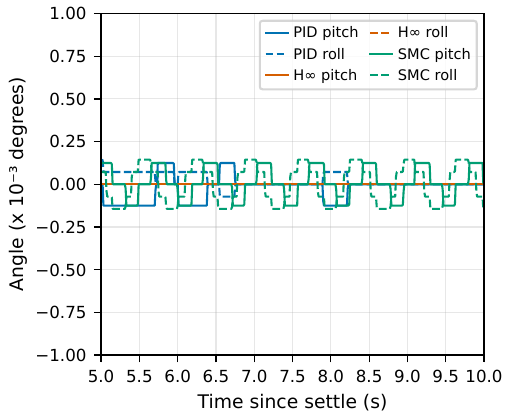}
    \caption{Steady-state residual on the real system: Controller behavior 5~s after the settling point ($\pm\,0.01^\circ$ around the target state) has been reached.}
    \label{fig:real_steady_state_behavior}
    \vspace{-0.3cm}
\end{figure}
\begin{figure}[h!]
    \centering
    \includegraphics[width=\linewidth]{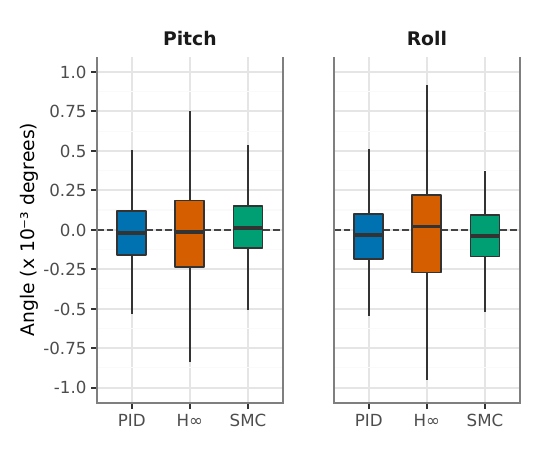}
    \caption{Inclinometer measurements, ground slope compensation activated (update rate: 1 Hz). While the robot is standing, all controllers achieve a sub-millidegree leveling precision.}
    \label{fig:boxplot_slope_comp}
    \vspace{-0.2cm}
\end{figure}

Figure \ref{fig:real_steady_state_behavior} shows the steady-state behavior of the controllers 5 seconds after the target has been reached.
The SMC and the PID controller oscillate around the target state within a range of $\pm250~\mu\mathrm{deg}$.
For the $\mathcal{H}_\infty$ controller, the curve is however completely flat. 

In~addition to the transient response experiments, we tested the slope compensation loop.
Figure \ref{fig:boxplot_slope_comp} shows the performance of the three controllers over a duration of 60 seconds.
All controllers repeatably compensate the ground slope with sub-millidegree precision.
The $\mathcal{H}_\infty$ controller stands out with the highest variance and the biggest outliers, while the SMC and the PID controller both show similar results.
We note, however, that these results are subject to noise since they lie within the resolution of the inclinometer, as described in Section \ref{sec:system_description}.
Table~\ref{tab:zero_hold_stats} contains detailed statistics on the respective controller performances.
\begin{table}[b!]
  \centering
  \caption{Controller performance statistics (all values $\times 10^{-4}$\,deg). Bold indicates best value per column and axis.}
  \label{tab:zero_hold_stats}
  \newcommand{\B}[1]{\bfseries #1}
  \sisetup{detect-weight=true, detect-inline-weight=math}
  \begin{tabular}{
    l
    l
    S[table-format = +1.2]
    S[table-format = +1.2]
    S[table-format = 1.2]
    S[table-format = +2.2]
    S[table-format = +2.2]
  }
    \toprule
    {Ctrl} & {Axis} & {Mean} & {Median} & {Std} & {Min} & {Max} \\
    \midrule
    \multirow{2}{*}{PID}
      & pitch &         -0.28  &         -0.19  & \B{2.10} &          -6.35  & \B{ 5.90} \\
      & roll  &         -0.46  &         -0.35  &     2.43  &          -8.96  &      8.17  \\
    \addlinespace
    \multirow{2}{*}{$\mathcal{H}_\infty$}
      & pitch & \B{-0.17} &          -0.15  &     3.18  &         -12.94  &     12.50  \\
      & roll  &     -0.69  & \B{ 0.11} &     4.21  &         -14.42  &      9.15  \\
    \addlinespace
    \multirow{2}{*}{SMC}
      & pitch &      0.17  & \B{ 0.10} &     2.19  & \B{ -5.44} &      6.13  \\
      & roll  & \B{-0.44} &     -0.41  & \B{ 1.81} & \B{ -5.24} & \B{  3.69} \\
    \bottomrule
  \end{tabular}
  \vspace{-0.2cm}
\end{table}

In the aforementioned experiments, the $\mathcal{H}_\infty$ and SMC controllers reached the target faster than the PID baseline. On the present stiff-platform setup, robustness properties are not yet being tested, and this difference mostly reflects the effective gains of the tuned controllers.
SMC and $\mathcal{H}_\infty$ allow for an explicit treatment of uncertainties. However, this is not exercised in the present static setup and is the subject of future work.
The complexity of the platform and the need to handle disturbances to achieve high-precision leveling, however, make these controllers particularly interesting.
Regarding the ground slope compensation performance with the UGV standing, no clear advantage for one particular control method can be observed.

%% file: sections/conclusion.tex
This work describes the free-floating testbed \mbox{Rootless-3} and provides the forward and inverse kinematics formulations of its leveling system.
For controlling this system, three controllers (PID, $\mathcal{H}_\infty$, SMC) were developed and their performances compared.
The results show significantly lower transient response times for the $\mathcal{H}_\infty$ and SMC controllers than for the PID baseline on this platform.
When compensating the ground slope using inclinometer measurements, we find that all controllers are able to achieve sub-millidegree leveling precision when the robot is standing still.
Achieving this level of precision matters because any residual leveling error causes the floating plate to drift, limiting the quality of the simulated microgravity environment.
These findings suggest that the interesting properties of the described robust controllers such as disturbance minimization or rejection might become useful for experiments where the robot base is not standing still.
The next step is to repeat this evaluation on the moving
base, where base acceleration, motion-induced vibration, and dynamic floor
interaction are present, and where the robustness properties of SMC and $\mathcal{H}_\infty$ would be exercised and could be verified.
Although a general trend towards robust control methods can be inferred, we note that the tuning of the respective control parameters has a large influence on the result. 
For future studies, controller hyperparameters should be examined more systematically in repeated trials, evaluating mean and standard deviation. 
A~higher update rate of the inclinometer would also benefit the system's performance on uneven terrain.
While this would be desirable, other directions, such as incorporating the tracking system into the control loop or using the moving base's wheel odometry in a controller that fuses both sensors, could also be investigated in future work.